\pdfoutput=1
\documentclass{article}

\usepackage[preprint]{neurips_2026}

\usepackage[utf8]{inputenc}
\usepackage[T1]{fontenc}
\usepackage{hyperref}
\hypersetup{pdftitle={Mask-Guided Weighted Pooling: Neutralizing Background Shortcuts via External Vision Priors},pdfauthor={Mohammedkaif Mohammedrafiq Kalagond, Niramay M. Patel, Rajeev Ranjan Dwivedi, Akshay Agarwal, Vinod K. Kurmi}}
\usepackage{url}
\usepackage{booktabs}
\usepackage{amsfonts}
\usepackage{nicefrac}
\usepackage{microtype}
\usepackage[dvipsnames]{xcolor}
\usepackage{amsmath}

\usepackage{amssymb}
\usepackage{multirow}
\usepackage{algorithm}
\usepackage{algorithmic}
\usepackage{wrapfig}
\usepackage{pifont}
\usepackage{graphicx}
\usepackage{caption}
\usepackage{enumitem}

\def\eg{\emph{e.g}\onedot} 

\makeatletter
\DeclareRobustCommand\onedot{\futurelet\@let@token\@onedot}
\def\@onedot{\ifx\@let@token.\else.\null\fi\xspace}
\makeatother
\usepackage{xspace}

\newcommand{\Description}[1]{}

\title{Mask-Guided Weighted Pooling: Neutralizing Background Shortcuts via External Vision Priors}

\author{%
  Mohammedkaif Mohammedrafiq Kalagond, Niramay M.\ Patel, \\
  \textbf{Rajeev Ranjan Dwivedi, Akshay Agarwal, Vinod K.\ Kurmi} \\
  Indian Institute of Science Education and Research Bhopal (IISERB) \\
  \texttt{\{mohammedkaif23, niramay23, rajeev22, akagarwal, vinodkk\}@iiserb.ac.in}
}

\begin{document}

\maketitle

\begin{abstract}
Deep image classifiers exploit spurious correlations between objects and their surroundings, reaching high average accuracy while failing on subgroups where the background no longer matches training. We present Mask-Guided Attention (MGA), a training-time intervention that injects an object-centric inductive bias into a CNN without changing its inference path. Given a coarse foreground mask obtained offline from an external pretrained vision prior, using either SAM or Grad-CAM from a fixed ImageNet-pretrained classifier, MGA replaces global average pooling with a mask-weighted variant governed by hyperparameter $\gamma$. Gradient factorization shows that this weighting concentrates pooled evidence on foreground pixels in the forward pass and gates convolutional updates toward object regions in the backward pass, so the mask shapes what is learned, not merely what is read out. Masks are used only during training: at inference, no mask is generated or
provided to the classifier, and MGA reverts to standard global average
pooling, requiring no mask-generation model and introducing no additional
inference-time computation. On three bias benchmarks, MGA raises average accuracy over a ResNet-50 baseline by 22.7 points on BAR, 6.4 on Waterbirds, and 9.5 on UTKFace, outperforming ten debiasing methods on average accuracy and closing most of the worst-group gap to minority-focused methods. We also analyze the trade-off between class-agnostic (SAM) and class-aware (Grad-CAM) priors, multi-depth guidance, and sensitivity to $\gamma$.
Code is available at \url{https://github.com/Mohammedkaif2004/Mask_guided_attention}.
\end{abstract}

\section{Introduction}
\label{sec:intro}

Modern image classifiers routinely achieve near-perfect benchmark accuracy while
relying on the wrong features. A chest X-ray model reported at 95\%
accuracy can turn out to be detecting hospital-specific scanner artifacts rather
than disease pathology \citep{article}; a pedestrian classifier may key on
asphalt textures and fail the moment a person steps onto grass
\citep{Geirhos_2020}; an animal recognizer trained on photographs
taken at zoos collapses when the same animals appear in the wild
\citep{beery2018recognitionterraincognita}. The common failure mode is \emph{shortcut learning}:
deep networks substitute easy-to-acquire background context for genuine object
evidence \citep{Geirhos_2020,ye2025cleverhansmiragecomprehensive}, and controlled
studies have shown that ImageNet-trained CNNs can predict the correct label from
\emph{backgrounds alone} \citep{xiao2020noisesignalroleimage}. When that co-occurrence shifts
at deployment, performance can collapse: on Waterbirds
\citep{sagawa2020distributionallyrobustneuralnetworks}, classifiers exceeding 90\% average accuracy
frequently fall below 60\% on waterbirds shown on land \citep{liu2021justtraintwiceimproving}; the same
pattern recurs in action recognition, where climbers are identified by rock
faces \citep{nam2020learningfailuretrainingdebiased}, in face attribute prediction, where gender
becomes entangled with skin tone or hairstyle \citep{zhang2017ageprogressionregressionconditionaladversarial}, and
across safety-critical domains where training and deployment distributions
diverge \citep{5995347}. A model that
looks reliable on average can therefore be unsafe and unfair for precisely the
subgroups that most need it to work.

Existing remedies fall along three lines, each with a recognized cost.
\emph{Group-robust optimization} (Group DRO
\citep{sagawa2020distributionallyrobustneuralnetworks}) directly minimizes worst-subgroup loss but
requires per-sample group annotations that are rarely available. Annotation-free alternatives such as JTT \citep{liu2021justtraintwiceimproving}, LfF \citep{nam2020learningfailuretrainingdebiased}, and CVaR DRO \citep{guo2024learningnoisylabelsconditional} reweight hard or
misclassified examples, yet their gains are dataset-dependent and they can
amplify label noise. \emph{Invariant representation} methods like IRM
\citep{arjovsky2020invariantriskminimization} formalize the right principle but are notoriously
brittle to optimize and frequently underperform ERM in practice \citep{liu2021justtraintwiceimproving}. A
third line, \emph{attention-based architectures} (CBAM \citep{woo2018cbamconvolutionalblockattention}, BAM
\citep{park2018bambottleneckattentionmodule}, SE-Nets \citep{hu2019squeezeandexcitationnetworks},
CSA-Net \citep{nikzad2024csanetchannelwisespatiallyautocorrelated}), reweights features to focus on salient regions, but
the attention itself is learned end-to-end from the same biased data and can
therefore \emph{reinforce} rather than break shortcuts: an attention map that
learns to look at water is no less spurious than a convolutional filter that
learns to detect water.

We argue that the missing ingredient is an external signal for \emph{where the
object is} that does not itself depend on the classifier being trained. Modern
pretrained vision models and post-hoc localization methods provide complementary
sources of such spatial priors. The Segment Anything Model (SAM)
\citep{kirillov2023segment}, a vision foundation model, produces
class-agnostic object masks with strong zero-shot generalization, while
Grad-CAM \citep{Selvaraju_2019} extracts class-discriminative saliency from a fixed pretrained classifier. Both can be applied
\emph{offline} and \emph{once}, decoupling the source of object knowledge from
the model being trained and breaking the circular dependency that limits purely
learned attention.

Building on this observation, we propose \textbf{MGA (Mask-Guided Attention)}, a
training-time intervention. Given a coarse foreground mask
for each image, MGA replaces the standard global average pooling (GAP) layer of
a ResNet-50 with a \emph{mask-weighted average pooling} (WAP) governed by a
single hyperparameter $\gamma > 1$ that boosts the pooling mass assigned to
foreground pixels. The effect is twofold. In the \emph{forward} pass, the
pooled representation is dominated by foreground features, so the classifier
head reads from object evidence rather than context. In the \emph{backward}
pass, as the gradient factorization in Eq.~\ref{eq:grad-factor} makes explicit,
the same weights act as a spatial gate on gradients flowing into convolutional
filters, so feature learning itself is pulled toward the object. The mask
therefore steers \emph{what is learned}, not just \emph{what is read out}. Importantly, masks are required only during training. At inference, no mask
is generated, stored, or supplied to the classifier: mask guidance is removed
and the network uses standard GAP, so the deployed inference pipeline is the
same as that of the corresponding vanilla backbone. The mask source can be swapped (SAM, Grad-CAM, or any future
segmentation oracle) without retraining the segmenter, and because guidance
sits at the pooling stage rather than in architectural surgery, the same
principle extends to other backbones.

Across three benchmarks chosen to stress different forms of bias, namely
Waterbirds (background context), BAR \citep{nam2020learningfailuretrainingdebiased} (action-scene
co-occurrence in real photographs), and UTKFace \citep{zhang2017ageprogressionregressionconditionaladversarial}
(demographic imbalance), MGA delivers consistent gains in average accuracy and
substantial gains on subgroups where backgrounds are most misleading. On
Waterbirds worst-group accuracy, methods with a worst-group focus such
as LWBC, uLA, and JTT retain an advantage (Section~\ref{sec:results}).

Our contributions are as follows:

\begin{itemize}
    \item A training-time mask-guided weighted pooling mechanism that
          \emph{simultaneously} reweights pooled activations and gradient
          flow, embedding an object-centric inductive bias into a CNN without
          modifying its architecture or inference path.
    \item A practical recipe that obtains foreground masks from external
      pretrained vision priors, using SAM or Grad-CAM derived from a
      frozen ImageNet-pretrained classifier, entirely offline and requiring
      no group labels, no environment supervision, or test-time mask access.
    \item Comprehensive empirical validation across three spurious-correlation
          benchmarks together with ablations on the foreground weight
          $\gamma$, single- versus multi-layer guidance, mask source, and
          compute overhead, including the
          average-versus-worst-group trade-off.
\end{itemize}

\section{Related Work}
\label{sec:related_work}

Our work connects robustness to spurious correlations, saliency-guided
training, attention mechanisms, and foundation-model priors.

\textbf{Spurious correlations and subgroup robustness.}
Background context is a well-established source of shortcut learning
\citep{xiao2020noisesignalroleimage,beery2018recognitionterraincognita,article}. Group DRO
\citep{sagawa2020distributionallyrobustneuralnetworks} directly optimizes worst-group performance
but requires group annotations. Label-free alternatives instead infer difficult
or bias-conflicting samples from model behavior: LfF
\citep{nam2020learningfailuretrainingdebiased} emphasizes samples misclassified by a biased model,
JTT \citep{liu2021justtraintwiceimproving} retrains on ERM errors, and LWBC \citep{kim2023learningdebiasedclassifierbiased} uses an ensemble
of biased classifiers for reweighting. Simple data balancing
\citep{idrissi2022simpledatabalancingachieves} and last-layer retraining
\citep{kirichenko2023layerretrainingsufficientrobustness} can also substantially improve subgroup robustness.
MGA is complementary to these approaches, acting directly on feature learning
through an external spatial prior rather than sample-level reweighting or
group-aware objectives.

\textbf{Invariant representation learning.}
IRM \citep{arjovsky2020invariantriskminimization} seeks predictors that remain stable across
environments, although optimization can be difficult and performance may not
consistently exceed ERM \citep{liu2021justtraintwiceimproving}. EIIL \citep{creager2021environmentinferenceinvariantlearning}
infers environments from data, while uLA \citep{tsirigotis2023grouprobustclassificationgroup} learns
latent group structure. In contrast, MGA does not infer environmental
invariance from training data; it introduces an explicit object-centric spatial
bias that discourages reliance on background context.

\textbf{Saliency-guided training.}
Methods such as Right for the Right Reasons \citep{ross2017rightrightreasonstraining} penalize
gradients in irrelevant regions, HINT \citep{selvaraju2019takinghintleveragingexplanations} aligns
attention with human supervision, and MaskTune \citep{taghanaki2022masktunemitigatingspuriouscorrelations}
masks predictive regions during a subsequent fine-tuning stage. MGA differs by
operating directly at the pooling stage in a single training procedure. Its
weighted pooling simultaneously changes the forward representation and
spatially scales backward gradients (Eq.~\ref{eq:grad-factor}), while the
guidance masks are obtained automatically rather than from human annotations.

\textbf{Attention mechanisms.}
CBAM \citep{woo2018cbamconvolutionalblockattention}, BAM
\citep{park2018bambottleneckattentionmodule}, SE-Nets
\citep{hu2019squeezeandexcitationnetworks}, and CSA-Net \citep{nikzad2024csanetchannelwisespatiallyautocorrelated} learn spatial or
channel-wise attention jointly with the classifier. Such attention can itself
exploit spurious correlations because it is optimized using the same biased
training signal. MGA instead injects an external prior: SAM provides
class-agnostic masks, while the Grad-CAM variant uses a fixed,
ImageNet-pretrained classifier that is independent of MGA training.

\textbf{External pretrained spatial priors.}
Foundation models provide rich pretrained structure that can guide downstream
learning. CLIP \citep{radford2021learningtransferablevisualmodels} captures open-vocabulary semantics,
DINO \citep{caron2021emergingpropertiesselfsupervisedvision} exhibits unsupervised object-level structure,
and SAM \citep{kirillov2023segment} provides class-agnostic segmentation masks.
While SAM has primarily been used as a labeling or segmentation tool, we use it,
and alternatively Grad-CAM from a frozen pretrained network, only once offline
to obtain foreground priors for classification training. To our knowledge,
foundation-model masks have not previously been used in this form to suppress
background shortcuts through weighted pooling whose effect jointly modulates
activations and gradient flow.

\section{Methodology}
\label{sec:method}

\begin{figure}[t]
\centering
\includegraphics[width=0.85\linewidth,trim=35 5 35 0,clip]{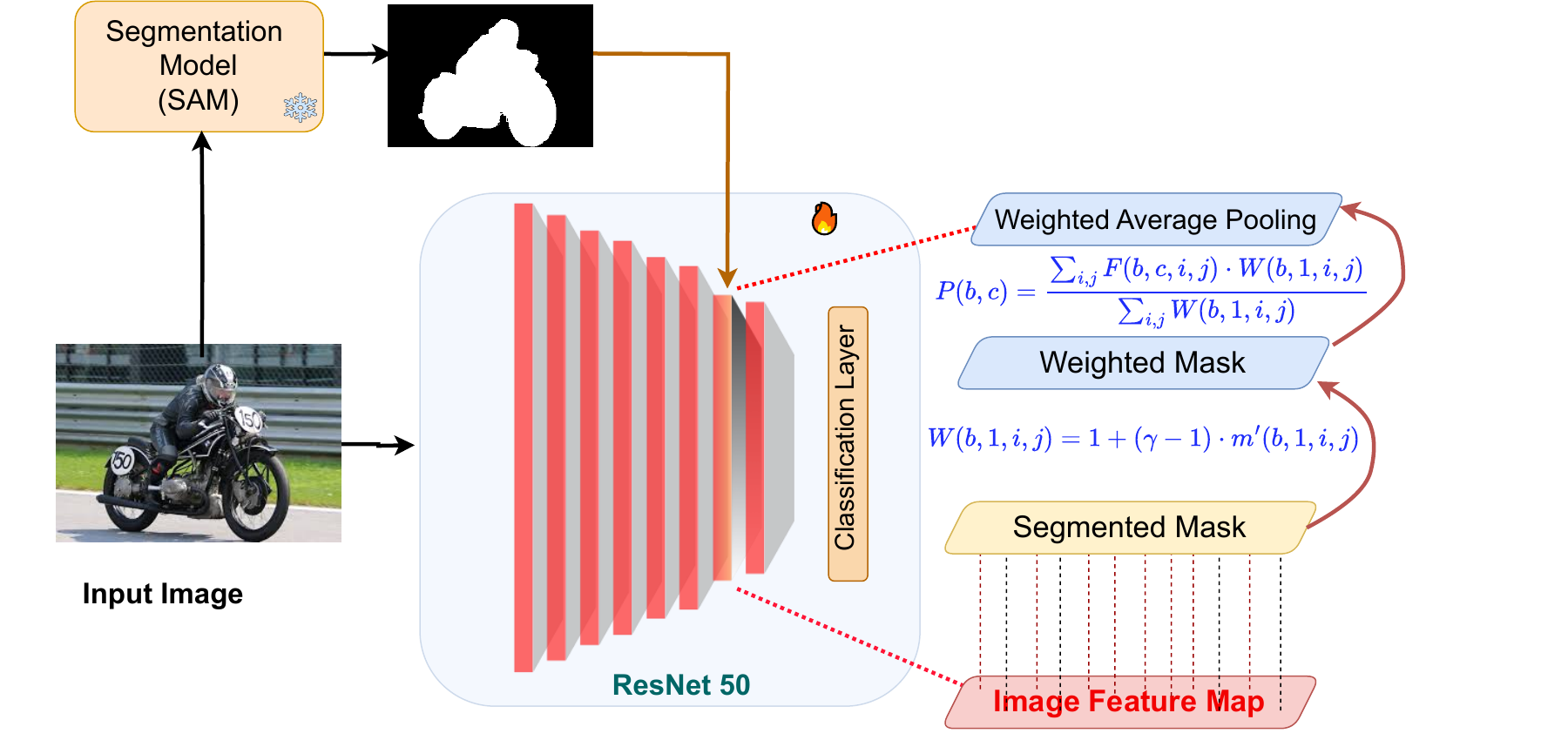}
\Description{Overview of the Mask-Guided Attention (MGA) pipeline. An input image is processed offline by either the Segment Anything Model (SAM) or a fixed ImageNet-pretrained model with Grad-CAM to obtain a foreground object mask. During training, the mask is resized to match the spatial resolution of the ResNet-50 feature maps and converted into spatial weights that assign greater weight to foreground locations. These weights are used in mask-weighted average pooling, emphasizing foreground features in the forward pass and increasing gradient contributions from foreground regions during backpropagation. The resulting pooled representation is passed to the classifier. During inference, mask guidance is removed and standard global average pooling is used, so no mask-generation model or additional computation is required.}

\caption{An external mask source, either SAM or Grad-CAM applied to a fixed
ImageNet-pretrained backbone, produces a binary foreground mask per image entirely
offline, before training begins. During training, the mask is downsampled and converted
into spatial weights for mask-weighted average pooling (WAP) inside a ResNet-50,
simultaneously shifting the pooled representation and the gradient flow toward
foreground. At inference, the model reverts to standard GAP and requires no masks,
incurring zero additional latency.} 
\label{fig:model}

\end{figure}

Standard training gives the network no signal about \emph{where to look}:
cross-entropy rewards any spatial configuration that separates classes, and
global average pooling treats every location as equally valid evidence.
MGA instead tells the pooling layer, at training time, which pixels belong
to the object. Foreground-weighted pooling forces the classifier to read
from object evidence and, by Eq.~\ref{eq:grad-factor}, gates convolutional
updates toward the same locations. At inference the weights are removed and
the network reverts to GAP. Figure~\ref{fig:model} shows the pipeline.

\subsection{Dataset Preparation}

We assume a labeled dataset $\mathcal{D} = \{(x_i, y_i, a_{i,1:K})\}_{i=1}^N$ with
class label $y \in \{1, \dots, C\}$ and optional metadata attributes $a_{1:K}$. A
grouper $f$ maps each sample to a subgroup index
\begin{equation}
g = f\!\left(y,\, a_1, \dots, a_K\right) \in \{1, \dots, G\},
\end{equation}
which we use exclusively for post-hoc evaluation of subgroup robustness. Crucially,
group labels are \emph{never} passed to the training loop; any robustness gains must
arise from mask-induced inductive bias alone, not from metadata leakage. Train and
validation splits are formed with stratification on $g$ to ensure that minority
subgroups are represented in evaluation.

\subsection{Mask Generation: Decoupling Object Knowledge from the Classifier}
\label{sec:mask_gen}

Purely learned attention is circular: trained on the same biased signal as the
backbone, it attends to the same shortcuts (Section~\ref{sec:related_work}).
Breaking this circle requires object-location knowledge that is
\emph{independent} of the classifier being trained. We use two such sources.

\paragraph{SAM masks.}
SAM \citep{kirillov2023segment} is a class-agnostic segmenter trained on over
one billion masks. Operating without class labels and generalizing across
domains, it yields foreground hypotheses statistically independent of the
spurious correlations in any particular classification dataset. For each image
$I_i$, \texttt{SamAutomaticMaskGenerator} produces binary region masks
\begin{equation}
\mathcal{M}_i = \{m_{i,1}, \dots, m_{i,K}\}, \qquad m_{i,k}(x,y) \in \{0,1\}.
\end{equation}
Each benchmark here has a single dominant salient object, so we take the
largest-area mask
\begin{equation}
\hat{m}_i = \arg\max_{m \in \mathcal{M}_i} \sum_{x,y} m(x,y)
\end{equation}
and keep its largest connected component to suppress isolated pixels:
\begin{equation}
m_i = \mathrm{LargestConnectedComponent}(\hat{m}_i).
\end{equation}
Even if $\hat{m}_i$ includes some background, the resulting pooling weights
add approximately zero-mean noise rather than a systematic bias toward any
confounding cue.

\paragraph{Grad-CAM masks.}
When a high-quality segmenter is unavailable or the domain resembles
ImageNet, we use saliency from a fixed pretrained classifier. Grad-CAM
\citep{Selvaraju_2019} heatmaps are precomputed offline from a vanilla
ImageNet-pretrained ResNet-50 that is held frozen during MGA training and
discarded afterward, so the mask source never observes the MGA loop. For
image $I_i$ with label $y_i$, the heatmap $H_i \in [0,1]^{H \times W}$ is
binarized as
\begin{equation}
m_i(x,y) = \mathbf{1}\!\left[H_i(x,y) \;\geq\; \tau_{\mathrm{GC}}\right],
\quad \tau_{\mathrm{GC}} =0.5
\end{equation}
and the largest connected component is retained as for SAM.

The two sources are complementary. SAM masks are class-agnostic and
geometrically precise, suited to background-context shortcuts. Grad-CAM
masks are coarser but class-discriminative, and work well when the target
domain is close to natural images. MGA is not tied to either oracle: any
mask that places more pooling mass on true foreground than on background
supplies an inductive bias in the right direction.

\paragraph{Common post-processing and foreground emphasis.}
We use SAM ViT-H with \texttt{SamAutomaticMaskGenerator} to precompute and
cache all masks offline. Native-resolution masks are resized and
center-cropped to $224{\times}224$ with nearest-neighbor interpolation to
preserve binary values. SAM is binarized at threshold 128 (of 255); Grad-CAM
as above.

Let $\pi = \frac{1}{H'W'}\sum_{i,j} m'(i,j)$ be the foreground area fraction
after downsampling to feature resolution. With pooling weights
\[
W(i,j) = 1 + (\gamma - 1)\,m'(i,j), \quad \gamma > 1,
\]
the fraction of pooling mass on foreground pixels is
\begin{equation}
\alpha_{\text{fg}}(\pi, \gamma)
= \frac{\gamma\,\pi}{\gamma\,\pi + (1-\pi)}
= \frac{1}{1 + \tfrac{1-\pi}{\gamma\,\pi}},
\label{eq:alpha-fg}
\end{equation}
which increases monotonically in both $\pi$ and $\gamma$. A modest
$\gamma > 1$ therefore amplifies object evidence whenever the mask assigns
slightly more mass to true foreground than to background, while still
preserving some sensitivity to global context. Larger $\gamma$ shrinks the
background contribution, up to the degenerate limit where only foreground
pixels contribute. We characterize sensitivity to $\gamma$ in
Section~\ref{sec:gamma}.

\noindent\textbf{Data augmentation and image--mask synchronization.}
Because shortcuts depend on object--scene spatial correlation, geometric
augmentation helps only if the mask follows the object. Random rotations,
horizontal flips, and random resized crops are applied \emph{jointly} to
image--mask pairs, with continuous interpolation on images and
nearest-neighbor resampling on masks to keep them binary. Photometric
jitter (brightness, contrast, saturation) is applied to images only.
Images are normalized with dataset-specific statistics; masks are
thresholded to $\{0,1\}$ before weighted pooling.

\subsection{Model Architecture: Intervening at the Pooling Stage}
\label{sec:arch}

We inject the spatial prior at the pooling stage rather than as an auxiliary
loss, an extra input channel, or a gate on intermediate feature maps.

First, pooling is the \emph{only} stage at which spatial information is discarded:
convolutional layers are inherently local and spatial, but GAP collapses all locations
into a single vector before the classification head. Intervening here suppresses
background information at the moment it would otherwise enter the classifier.

Second, a spatial weighting on the pooled output is a gate on the backward
pass, steering feature learning toward foreground regions throughout training.
We adopt a ResNet-50 backbone \citep{he2015deepresiduallearningimage} with a linear classifier $f(\cdot)$
over $C$ classes. Given a batch $x \in \mathbb{R}^{B \times 3 \times H \times W}$, the
backbone outputs feature maps $F \in \mathbb{R}^{B \times D \times H' \times W'}$ (for
\texttt{layer4}: $D{=}2048$, $H'{=}W'{=}7$). Let $m \in \{0,1\}^{B \times 1 \times H
\times W}$ be the training-time mask. We align it to feature resolution via
nearest-neighbor downsampling:
\begin{equation}
m'(b,1,i,j) = m\!\left(b,1,
    \left\lfloor \tfrac{iH}{H'} \right\rfloor,
    \left\lfloor \tfrac{jW}{W'} \right\rfloor\right),
\end{equation}
and define spatial weights
\begin{equation}
W(b,1,i,j) = 1 + (\gamma - 1)\,m'(b,1,i,j).
\end{equation}
Mask-weighted average pooling (WAP) then produces the pooled descriptor
\begin{equation}
P(b,c) =
\frac{\displaystyle\sum_{i,j} F(b,c,i,j)\; W(b,1,i,j)}
     {\displaystyle\sum_{i,j} W(b,1,i,j)}
\;\in\; \mathbb{R}^{B \times D},
\end{equation}
which is passed to the linear head for logits $z = f(P) \in \mathbb{R}^{B \times C}$.

\paragraph{Gradient factorization.}
The mechanism's effect on feature learning follows directly from the chain rule. The
gradient of the loss with respect to the feature map factorizes as:
\begin{equation}
\frac{\partial \mathcal{L}}{\partial F(b,c,i,j)}
\;=\;
\underbrace{
    \frac{W(b,1,i,j)}{\displaystyle\sum_{u,v} W(b,1,u,v)}
}_{\text{spatial gate}}
\cdot
\frac{\partial \mathcal{L}}{\partial P(b,c)}.
\label{eq:grad-factor}
\end{equation}
The mask weight $W(b,1,i,j)$ appears directly in the gradient scaling factor, giving
foreground locations a proportionally larger update signal than background locations at
every training step. Convolutional filters are therefore not merely read out from a
foreground-weighted representation; they are \emph{trained} to encode
foreground-discriminative features. This dual effect on activations in the forward pass
and on gradients in the backward pass, achieved through a single change at the pooling
stage, distinguishes MGA from regularization-based alternatives that constrain one or
the other in isolation.

At inference, the mask-generation pipeline is not used at all. No SAM or
Grad-CAM mask is generated or provided to the classifier, and WAP is replaced
by standard GAP ($W \equiv 1$). Thus, the primary single-layer MGA model
follows the same inference path and incurs the same inference cost as the
vanilla ResNet-50 baseline.

We optimize for $E$ epochs with Adam~\citep{kingma2017adammethodstochasticoptimization} at initial learning
rate $\eta_{\max}$ and weight decay, under cosine annealing
\citep{loshchilov2017sgdrstochasticgradientdescent}:
$\eta_t = \eta_{\min} + \tfrac{1}{2}(\eta_{\max} - \eta_{\min})\bigl(1 + \cos(\pi t / E)\bigr)$.
The objective is standard cross-entropy on logits $z$ with one-hot labels $y$:
\begin{equation}
\mathcal{L} = -\frac{1}{B}\sum_{b,c} y_{b,c} \log p_{b,c},
\qquad
p_{b,c} = \mathrm{softmax}(z_b)_c.
\end{equation}
No subgroup labels, environment annotations, or auxiliary losses are used; the
entire debiasing effect flows through mask-weighted pooling and its induced
gradient gate. Algorithm~\ref{alg:mask_attention} in the appendix summarizes
the full procedure.

\subsection{Multi-Layer Mask-Guided Attention}
\label{sec:multilayer}

Spurious correlations are not confined to the final layer of a deep network. Background
textures are often encoded by mid-level filters well before high-level semantic features
emerge \citep{Geirhos_2020}, meaning that a
shortcut absorbed at \texttt{layer3} may persist through subsequent computation and
contaminate the final representation even if \texttt{layer4} is debiased in isolation.
Applying WAP at a single layer therefore addresses only part of the problem.

To suppress background features at multiple levels of abstraction simultaneously, we
apply mask guidance at both \texttt{layer3} (mid-level parts and textures,
$F_3 \in \mathbb{R}^{B \times 1024 \times 14 \times 14}$) and \texttt{layer4}
(high-level semantics, $F_4 \in \mathbb{R}^{B \times 2048 \times 7 \times 7}$). The
same foreground weight $\gamma$ governs both layers, with the mask downsampled
independently to each feature resolution. Weighted pooling at both scales yields
{
\begin{equation}
\begin{aligned}
P_3(b,c) &= \frac{\sum_{i,j} F_3(b,c,i,j)\,W_3(b,1,i,j)}
{\sum_{i,j} W_3(b,1,i,j)}, \\[4pt]
P_4(b,c) &= \frac{\sum_{i,j} F_4(b,c,i,j)\,W_4(b,1,i,j)}
{\sum_{i,j} W_4(b,1,i,j)}.
\end{aligned}
\end{equation}}
The concatenated descriptor $P = [P_3;\, P_4] \in \mathbb{R}^{B \times 3072}$ is then
passed to a linear head for logits $z \in \mathbb{R}^{B \times C}$. At inference, GAP
replaces WAP at both layers. Multi-layer guidance is particularly valuable in
cross-context scenarios, where recognizing an object in an unfamiliar background
requires that no intermediate layer has already committed to a background-driven
representation. We validate this empirically in Section~\ref{sec:results}.
\section{Experimental Results and Analysis}
\label{sec:experiments}
\label{sec:datasets}

We conduct experiments on three benchmarks widely used to study spurious
correlations and subgroup robustness, each chosen to stress a distinct form
of background bias.

\noindent\textbf{BAR (Bias-Action Recognition)}~\citep{nam2020learningfailuretrainingdebiased} evaluates robustness to spurious correlations between human actions and characteristic background scenes. Built from the imSitu dataset~\citep{7780966}, each action category (\eg, climbing, diving, fishing) is strongly associated with a characteristic background (\eg, rock face, underwater, riverbank), creating a shortcut that models can exploit instead of learning the action itself.

\noindent\textbf{UTKFace}~\citep{zhang2017ageprogressionregressionconditionaladversarial} is a large-scale facial image dataset for evaluating model fairness under demographic imbalance. The task is gender classification with ethnicity as the bias attribute, comprising 18{,}964 training, 2{,}370 validation, and 2{,}371 test samples.

\noindent\textbf{Waterbirds}~\citep{sagawa2020distributionallyrobustneuralnetworks} is a standard benchmark for background shortcuts, constructed by placing CUB-200~\citep{wah2011cub200} birds on Places~\citep{zhou2016placesimagedatabasedeep} backgrounds. About $95\%$ of training samples follow the natural bird--background correlation, while $5\%$ are bias-conflicting. We evaluate the four class--background groups: \textit{LL}, \textit{LW}, \textit{WL}, and \textit{WW}.

\subsection{Main Results}
\label{sec:results}

We evaluate MGA on the three benchmarks. All results are averaged
over three random seeds and reported as mean$\,\pm\,$std at $\gamma\!=\!1.5$,
identified by the sensitivity analysis in Section~\ref{sec:gamma}.
Unless stated otherwise, MGA refers to the SAM-mask variant; Grad-CAM
variant results are reported alongside to characterize dependence on mask
source. We compare
against ERM and representative debiasing and subgroup-robustness methods
listed in Table~\ref{tab:gamma4_cross}. Unlike several competing methods,
MGA requires no group annotations.

\begin{table}[H]
\centering

\caption{\textbf{Cross-benchmark results} for BAR and Waterbirds at
$\gamma\!=\!1.5$. Bold indicates best per column. MGA (SAM) attains the
highest BAR and Waterbirds average accuracy.}
\label{tab:gamma4_cross}
\scalebox{0.925}{
\begin{tabular}{lccc}
\toprule
\multirow{2}{*}{Method} & BAR & \multicolumn{2}{c}{Waterbirds} \\
\cmidrule(lr){2-2}\cmidrule(lr){3-4}
 & Average & Average & Conflicting \\
\midrule
Vanilla                              & $58.00 \pm 1.39$           & $91.20 \pm 0.76$           & $74.31 \pm 1.53$ \\
LWBC~\citep{kim2023learningdebiasedclassifierbiased}                     & $68.45 \pm 1.30$           & $88.90 \pm 1.60$           & $\mathbf{87.22 \pm 1.10}$ \\
LfF~\citep{nam2020learningfailuretrainingdebiased}         & $69.98 \pm 2.76$           & $90.50$                    & $75.20$ \\
JTT~\citep{liu2021justtraintwiceimproving}                       & $68.53 \pm 3.29$           & $93.60$                    & $84.30$ \\
DFA~\citep{lee2021learningdebiasedrepresentationdisentangled}           & $64.70 \pm 2.06$           & $82.77 \pm 1.40$           & $66.00 \pm 2.00$ \\
EIIL~\citep{creager2021environmentinferenceinvariantlearning}   & $65.44 \pm 1.17$           & $96.90$                    & $78.70$ \\
George~\citep{sohoni2022subclassleftbehindfinegrained}           & NA                         & $95.50 \pm 2.00$           & $76.20$ \\
SIFER~\citep{tiwari2023overcomingsimplicitybiasdeep}     & $65.75 \pm 1.84$           & $96.11 \pm 0.60$           & $77.22 \pm 0.40$ \\
uLA~\citep{tsirigotis2023grouprobustclassificationgroup}       & NA                         & $91.50 \pm 0.70$           & $86.10 \pm 1.50$ \\
EvA-E~\citep{he2025eva}               & $73.70 \pm 0.80$           & $96.35 \pm 0.70$           & $81.31 \pm 1.50$ \\
\midrule
\textbf{MGA (SAM)}                   & $\mathbf{80.73 \pm 0.81}$  & $\mathbf{97.64 \pm 0.30}$  & $82.74 \pm 1.84$ \\
\textbf{MGA (Grad-CAM)}              & $80.43 \pm 0.53$           & $92.23 \pm 0.37$           & $85.37 \pm 0.87$ \\
\bottomrule
\end{tabular}}

\end{table}

\begin{wraptable}{r}{0.75\linewidth}
\centering
\caption{\textbf{UTKFace (gender classification).}}
\label{tab:result_utkface}
\resizebox{\linewidth}{!}{%
\begin{tabular}{lcc}
\toprule
\textbf{Method} & \textbf{Accuracy (\%)} & \textbf{F1-score (\%)} \\
\midrule
Vanilla                              & $83.57 \pm 0.48$ & $83.56 \pm 0.48$ \\
Weighting~\citep{wang2020fairnessvisualrecognitioneffective}             & $83.30 \pm 0.28$ & $83.30 \pm 0.28$ \\
LfF~\citep{nam2020learningfailuretrainingdebiased}         & $45.47 \pm 0.82$ & $44.21 \pm 1.21$ \\
CGL-FairHSIC~\citep{jung2022learningfairclassifierspartially} & $91.28 \pm 0.26$ & $91.28 \pm 0.26$ \\
VLBC~\citep{dinca2024wacv}           & $83.08 \pm 0.18$ & $83.06 \pm 0.18$ \\
\textbf{MGA (SAM)}                   & $\mathbf{93.05 \pm 0.21}$ & $\mathbf{95.34 \pm 2.16}$ \\
\textbf{MGA (Grad-CAM)}              & $92.97 \pm 0.30$ & $92.95 \pm 0.21$ \\
\bottomrule
\end{tabular}}
\end{wraptable}

\paragraph{BAR.}
On BAR, where actions co-occur with characteristic scenes, MGA produces
the largest improvement among the compared methods
(Table~\ref{tab:gamma4_cross}). The SAM variant reaches
$80.73\!\pm\!0.81\%$ average accuracy, exceeding vanilla ResNet-50
($58.00\%$) by $22.7$ points and the strongest compared baseline
(EvA-E, $73.70\%$) by $7.0$ points. The Grad-CAM variant closely tracks
this performance at $80.43\!\pm\!0.53\%$, indicating that the proposed
training-time spatial guidance is effective with both class-agnostic
segmentation masks and class-aware saliency priors.

\paragraph{UTKFace.}
On UTKFace, where ethnicity correlates with gender labels, MGA achieves
state-of-the-art accuracy and F1 (Table~\ref{tab:result_utkface}). The SAM
variant reaches $93.05\!\pm\!0.21\%$ accuracy and $95.34\!\pm\!2.16\%$ F1,
improving over CGL-FairHSIC by $1.77$ and $4.06$ points despite that method
using fairness regularization with partial group labels. LfF collapses to
$45.47\%$, below vanilla ERM: loss-based reweighting fails when the bias
attribute is entangled with class-discriminative features, making
misclassified samples unreliable proxies for bias-conflicting examples.
MGA sidesteps this by constraining the \emph{spatial source} of evidence
rather than per-sample loss weights.

\begin{figure}[t]
\centering
\includegraphics[width=\linewidth]{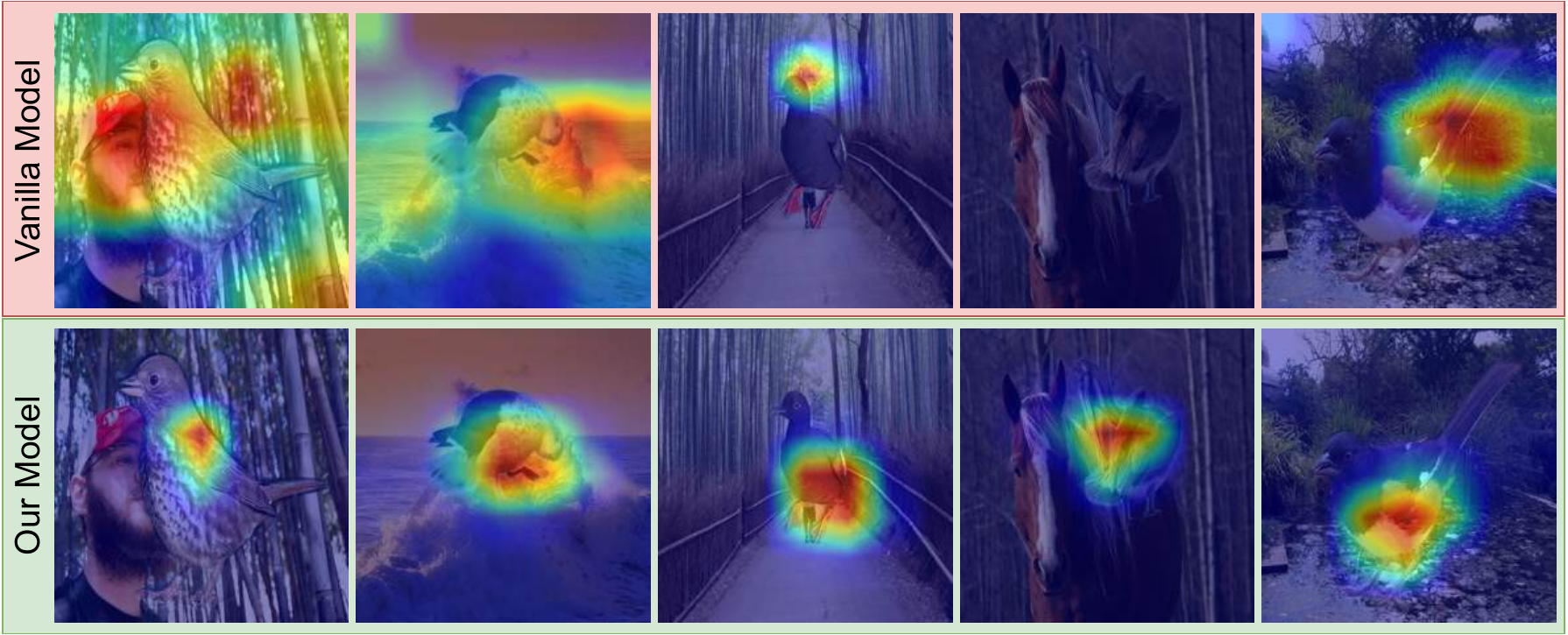}
\Description{Grad-CAM of waterbirds dataset to visualise that the model actually focuses.}
\caption{Grad-CAM visualizations on Waterbirds test set.}
\label{fig:gradcam}
\end{figure}
\paragraph{Waterbirds.}
MGA (SAM) attains the highest average accuracy among the compared methods,
$97.64\!\pm\!0.30\%$ versus $91.20\%$ for vanilla ERM
(Table~\ref{tab:gamma4_cross}). On the bias-conflicting subgroup it
improves ERM from $74.31\%$ to $82.74\!\pm\!1.84\%$, though
minority-focused methods such as LWBC and uLA remain stronger. Grad-CAM
further raises conflicting-group accuracy to $85.37\!\pm\!0.87\%$ at the
cost of lower average accuracy ($92.23\%$), revealing a mask-dependent
trade-off between average and conflicting-group performance.
Figure~\ref{fig:gradcam} shows the resulting shift from background toward
foreground evidence.

\begin{wrapfigure}{r}{0.7\linewidth}
\centering
\includegraphics[width=\linewidth]{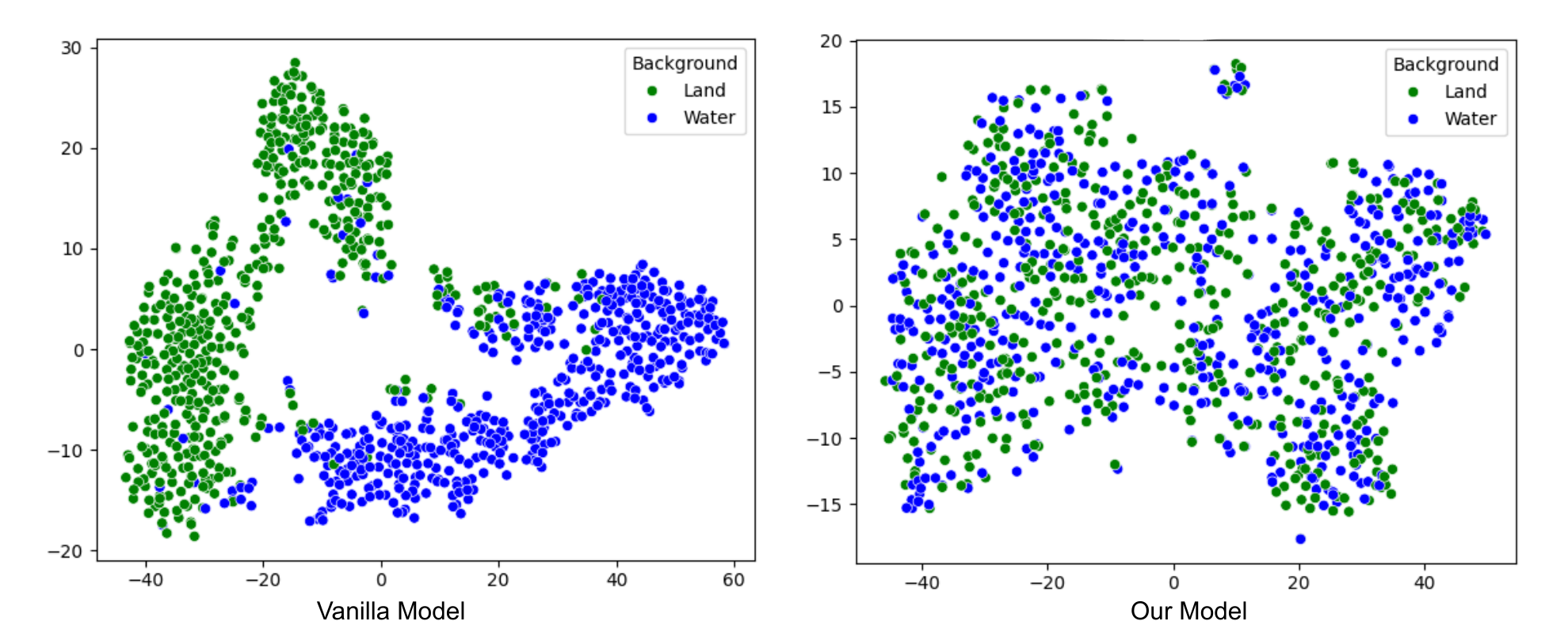}
\Description{Two-dimensional t-SNE visualization of penultimate-layer feature representations for Waterbirds test images. The visualization compares the learned feature distributions across bird classes and background conditions. Features learned with Mask-Guided Attention show reduced separation according to background and greater mixing of samples from different background environments, indicating that the learned representation is less dependent on the spurious land-versus-water background cue and more strongly organized around foreground bird information.}
\caption{t-SNE~\citep{JMLR:v9:vandermaaten08a} of penultimate-layer features on the Waterbirds
test set.}
\label{fig:tsne}
\end{wrapfigure}
\paragraph{Synthesis.}
Three claims hold across the benchmarks. First, MGA improves average
accuracy on every dataset. Second, on the Waterbirds bias-conflicting
subgroup, minority-focused methods (LWBC, uLA, JTT) retain an edge; MGA
closes most of this gap, and Grad-CAM matches them without annotation.
Third, SAM and Grad-CAM behave similarly, so practitioners can swap mask
sources. Eq.~\ref{eq:grad-factor} explains the trade: a tight
class-agnostic prior (SAM) gates gradients hard onto foreground, while a
coarser class-aware prior (Grad-CAM) gates more softly across subgroups.
Figure~\ref{fig:tsne} shows the corresponding mixing of backgrounds in
feature space.

\noindent \paragraph{Multi-Layer Mask Guidance}
\label{sec:multilayer_results}

We compare guidance at \texttt{layer4} alone with joint guidance at
\texttt{layer3} and \texttt{layer4} on Waterbirds
(Table~\ref{tab:attention_results}). Average accuracy changes little across
configurations, while double-layer guidance improves worst-group accuracy at
$\gamma=2$ and $4$, achieving the best value of $78.92\%$ at $\gamma=4$.
This suggests that intermediate-layer guidance becomes more beneficial under
stronger foreground weighting.

\begin{table}[h]
\centering

\caption{\textbf{Single- vs.\ double-layer guidance on Waterbirds.}
Values are mean accuracy over three seeds.}
\label{tab:attention_results}
\scalebox{0.8}{
\begin{tabular}{c|ccccc|ccccc}
\toprule
& \multicolumn{5}{c|}{\textbf{Double-layer}}
& \multicolumn{5}{c}{\textbf{Single-layer}} \\
\cmidrule(lr){2-6}\cmidrule(lr){7-11}
$\gamma$ & Avg & LL & LW & WL & WW
         & Avg & LL & LW & WL & WW \\
\midrule
1.5 & 97.58 & 99.14 & 82.26 & 75.54 & 96.26
    & 97.64 & 99.24 & 84.41 & 76.89 & 95.74 \\
2   & 97.81 & 99.10 & 87.48 & 78.56 & 96.36
    & 97.92 & 99.29 & 85.23 & 77.41 & 96.68 \\
3   & 97.82 & 99.44 & 85.66 & 73.83 & 95.85
    & 97.88 & 99.50 & 82.57 & 75.03 & 96.57 \\
4   & 97.47 & 98.92 & 83.44 & \textbf{78.92} & 96.10
    & 97.88 & 99.32 & 86.51 & 75.44 & 96.26 \\
\bottomrule
\end{tabular}
}
\end{table}

\begin{figure*}[!t]
\centering

\begin{minipage}[t]{0.485\textwidth}
\vspace{0pt}
\centering

\captionof{table}{\textbf{Average accuracy across $\gamma$.}}
\label{tab:gamma_ablation_combined}

\small
\setlength{\tabcolsep}{3.5pt}
\begin{tabular}{ccccc}
\toprule
\multirow{2}{*}{$\gamma$}
& \multicolumn{2}{c}{\textbf{MGA (SAM)}}
& \multicolumn{2}{c}{\textbf{MGA (Grad-CAM)}} \\
\cmidrule(lr){2-3}\cmidrule(lr){4-5}
& BAR & Waterbirds & BAR & Waterbirds \\
\midrule
1.5 & $\mathbf{80.73}$ & $97.64$
    & $\mathbf{80.43}$ & $\mathbf{92.23}$ \\
2   & $79.57$ & $\mathbf{97.92}$
    & $80.12$ & $91.68$ \\
3   & $79.12$ & $97.88$
    & $80.02$ & $91.43$ \\
4   & $78.04$ & $97.88$
    & $78.80$ & $90.62$ \\
\bottomrule
\end{tabular}

\end{minipage}
\hfill
\begin{minipage}[t]{0.49\textwidth}
\vspace{0pt}
\centering

\includegraphics[
    width=1\linewidth
]{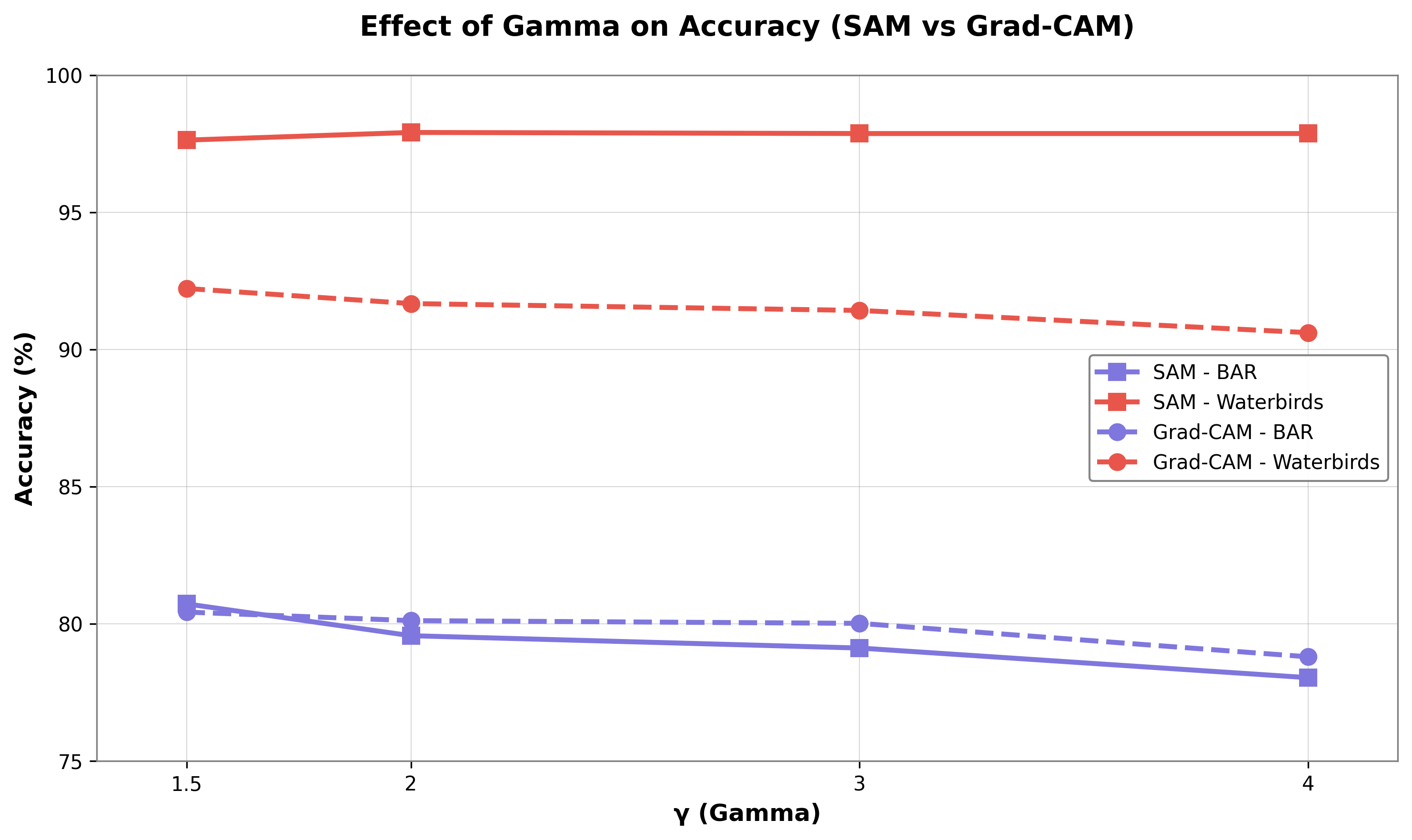}

\captionof{figure}{
Average accuracy vs.\
\texorpdfstring{$\gamma$}{gamma}.
}
\label{fig:gamma_curve}

\end{minipage}

\end{figure*}
\noindent \paragraph{Sensitivity to Foreground Weight $\gamma$}
\label{sec:gamma}
Table~\ref{tab:gamma_ablation_combined} and Figure~\ref{fig:gamma_curve}
show that BAR is more sensitive to $\gamma$ than Waterbirds. Increasing
$\gamma$ from $1.5$ to $4$ reduces BAR accuracy by $2.7$ points for SAM
and $1.6$ points for Grad-CAM, whereas Waterbirds varies by only $0.3$
and $1.6$ points, respectively. We therefore use $\gamma=1.5$ as the
default across benchmarks.

\begin{table}[h]
\centering
\caption{\textbf{Compute overhead vs.\ vanilla ResNet-50} (50 epochs, $224\!\times\!224$).}
\label{tab:compute}
\scalebox{0.85}{
\begin{tabular}{lccc}
\toprule
\textbf{Metric} & \textbf{Vanilla} & \textbf{MGA} & \textbf{Overhead} \\
\midrule
Training FLOPs / epoch (GBil.) & $314.01$      & $619.74$      & $1.97\times$ \\
Total training FLOPs (GBil.)   & $15{,}700.46$ & $30{,}986.97$ & $1.97\times$ \\
Parameters (M)                 & $23.51$       & $23.51$       & $1.00\times$ \\
Inference FLOPs                & baseline      & baseline      & $1.00\times$ \\
\midrule
\multicolumn{4}{l}{\textit{One-time offline mask pre-computation:}} \\
SAM (ViT-H) mask gen.\ (GBil.) & \multicolumn{2}{c}{2530.00} & -- \\
Grad-CAM mask gen.\ (GBil.)    & \multicolumn{2}{c}{12.42} & -- \\
\bottomrule
\end{tabular}}
\end{table}

\noindent \paragraph{Computational Cost}
\label{sec:compute}

Table~\ref{tab:compute} summarizes MGA's overhead relative to a vanilla ResNet-50.
Since weighted pooling adds no learnable parameters, the parameter count is identical ($23.51$M).
Training FLOPs roughly double ($+97.4\%$) due to mask broadcasting and per-pixel weighting,
while inference cost is unchanged because mask guidance is disabled at test time.
SAM (ViT-H) masks are computed offline once and cached, amortizing the cost across all runs.
Grad-CAM masks require a single forward-backward pass per image through a frozen ResNet-50.
\section{Discussion and Conclusion}

MGA shows that object-centric priors at training time can mitigate background
shortcuts without altering inference. Mask-guided weights shift the pooling
measure and gate gradients so representations favor object evidence over
spurious context, yielding consistent gains on BAR, Waterbirds, and UTKFace.
As derived in the appendix, increasing $\gamma$ shrinks the background share
of pooled mass and scales background gradients by $1/\gamma$.

Benefits are strongest with deeper-layer guidance (\eg, layer3 and layer4)
and a moderate $\gamma$. Offline masks leave deployment computationally
light. The main trade-off is average versus worst-group accuracy: without
group supervision, MGA prioritizes average performance, and explicit
worst-group objectives are needed to close the gap on bias-conflicting
subgroups. Imperfect masks remain a limitation: the largest-area heuristic
may capture irrelevant background, and excessive $\gamma$ can suppress
useful context. Grad-CAM quality depends on how well the frozen ImageNet
model localizes objects; out-of-distribution images may yield poor saliency.

Overall, MGA is a simple, scalable way to embed an object-centric inductive
bias into a CNN, shown here on ResNet-50. It complements group-robust and
reweighting methods by reducing shortcut features at the representation
level, remaining annotation-free and test-time-efficient. Future work
includes additional backbones (e.g., ViTs, EfficientNet), adaptive or
text-guided priors, multimodal integration, and tighter guarantees under
structured mask noise.

\clearpage

\bibliographystyle{plainnat}
\bibliography{egbib}

@misc{sagawa2020distributionallyrobustneuralnetworks,
      title={Distributionally Robust Neural Networks for Group Shifts: On the Importance of Regularization for Worst-Case Generalization}, 
      author={Shiori Sagawa and Pang Wei Koh and Tatsunori B. Hashimoto and Percy Liang},
      year={2020},
      eprint={1911.08731},
      archivePrefix={arXiv},
      primaryClass={cs.LG},
      url={https://arxiv.org/abs/1911.08731}, 
}

@misc{liu2021justtraintwiceimproving,
      title={Just Train Twice: Improving Group Robustness without Training Group Information}, 
      author={Evan Zheran Liu and Behzad Haghgoo and Annie S. Chen and Aditi Raghunathan and Pang Wei Koh and Shiori Sagawa and Percy Liang and Chelsea Finn},
      year={2021},
      eprint={2107.09044},
      archivePrefix={arXiv},
      primaryClass={cs.LG},
      url={https://arxiv.org/abs/2107.09044}, 
}

@misc{arjovsky2020invariantriskminimization,
      title={Invariant Risk Minimization}, 
      author={Martin Arjovsky and L{\'e}on Bottou and Ishaan Gulrajani and David Lopez-Paz},
      year={2020},
      eprint={1907.02893},
      archivePrefix={arXiv},
      primaryClass={stat.ML},
      url={https://arxiv.org/abs/1907.02893}, 
}

@misc{woo2018cbamconvolutionalblockattention,
      title={CBAM: Convolutional Block Attention Module}, 
      author={Sanghyun Woo and Jongchan Park and Joon-Young Lee and In So Kweon},
      year={2018},
      eprint={1807.06521},
      archivePrefix={arXiv},
      primaryClass={cs.CV},
      url={https://arxiv.org/abs/1807.06521}, 
}

@misc{lee2021learningdebiasedrepresentationdisentangled,
      title={Learning Debiased Representation via Disentangled Feature Augmentation}, 
      author={Jungsoo Lee and Eungyeup Kim and Juyoung Lee and Jihyeon Lee and Jaegul Choo},
      year={2021},
      eprint={2107.01372},
      archivePrefix={arXiv},
      primaryClass={cs.LG},
      url={https://arxiv.org/abs/2107.01372}, 
}

@misc{hu2019squeezeandexcitationnetworks,
      title={Squeeze-and-Excitation Networks}, 
      author={Jie Hu and Li Shen and Samuel Albanie and Gang Sun and Enhua Wu},
      year={2019},
      eprint={1709.01507},
      archivePrefix={arXiv},
      primaryClass={cs.CV},
      url={https://arxiv.org/abs/1709.01507}, 
}

@misc{creager2021environmentinferenceinvariantlearning,
      title={Environment Inference for Invariant Learning}, 
      author={Elliot Creager and J{\"o}rn-Henrik Jacobsen and Richard Zemel},
      year={2021},
      eprint={2010.07249},
      archivePrefix={arXiv},
      primaryClass={cs.LG},
      url={https://arxiv.org/abs/2010.07249}, 
}

@misc{sohoni2022subclassleftbehindfinegrained,
      title={No Subclass Left Behind: Fine-Grained Robustness in Coarse-Grained Classification Problems}, 
      author={Nimit S. Sohoni and Jared A. Dunnmon and Geoffrey Angus and Albert Gu and Christopher R{\'e}},
      year={2022},
      eprint={2011.12945},
      archivePrefix={arXiv},
      primaryClass={cs.LG},
      url={https://arxiv.org/abs/2011.12945}, 
}

@misc{radford2021learningtransferablevisualmodels,
      title={Learning Transferable Visual Models From Natural Language Supervision}, 
      author={Alec Radford and Jong Wook Kim and Chris Hallacy and Aditya Ramesh and Gabriel Goh and Sandhini Agarwal and Girish Sastry and Amanda Askell and Pamela Mishkin and Jack Clark and Gretchen Krueger and Ilya Sutskever},
      year={2021},
      eprint={2103.00020},
      archivePrefix={arXiv},
      primaryClass={cs.CV},
      url={https://arxiv.org/abs/2103.00020}, 
}

@misc{caron2021emergingpropertiesselfsupervisedvision,
      title={Emerging Properties in Self-Supervised Vision Transformers}, 
      author={Mathilde Caron and Hugo Touvron and Ishan Misra and Herv{\'e} J{\'e}gou and Julien Mairal and Piotr Bojanowski and Armand Joulin},
      year={2021},
      eprint={2104.14294},
      archivePrefix={arXiv},
      primaryClass={cs.CV},
      url={https://arxiv.org/abs/2104.14294}, 
}

@misc{kirillov2023segment,
      title={Segment Anything}, 
      author={Alexander Kirillov and Eric Mintun and Nikhila Ravi and Hanzi Mao and Chloe Rolland and Laura Gustafson and Tete Xiao and Spencer Whitehead and Alexander C. Berg and Wan-Yen Lo and Piotr Doll{\'a}r and Ross Girshick},
      year={2023},
      eprint={2304.02643},
      archivePrefix={arXiv},
      primaryClass={cs.CV},
      url={https://arxiv.org/abs/2304.02643}, 
}

@misc{nam2020learningfailuretrainingdebiased,
      title={Learning from Failure: Training Debiased Classifier from Biased Classifier}, 
      author={Junhyun Nam and Hyuntak Cha and Sungsoo Ahn and Jaeho Lee and Jinwoo Shin},
      year={2020},
      eprint={2007.02561},
      archivePrefix={arXiv},
      primaryClass={cs.LG},
      url={https://arxiv.org/abs/2007.02561}, 
}

@misc{jung2022learningfairclassifierspartially,
      title={Learning Fair Classifiers with Partially Annotated Group Labels}, 
      author={Sangwon Jung and Sanghyuk Chun and Taesup Moon},
      year={2022},
      eprint={2111.14581},
      archivePrefix={arXiv},
      primaryClass={cs.LG},
      url={https://arxiv.org/abs/2111.14581}, 
}

@misc{wang2020fairnessvisualrecognitioneffective,
      title={Towards Fairness in Visual Recognition: Effective Strategies for Bias Mitigation}, 
      author={Zeyu Wang and Klint Qinami and Ioannis Christos Karakozis and Kyle Genova and Prem Nair and Kenji Hata and Olga Russakovsky},
      year={2020},
      eprint={1911.11834},
      archivePrefix={arXiv},
      primaryClass={cs.CV},
      url={https://arxiv.org/abs/1911.11834}, 
}

@inproceedings{dinca2024wacv,
    author    = {D'Inc\`{a}, Moreno and Tzelepis, Christos and Patras, Ioannis and Sebe, Nicu},
    title     = {Improving Fairness Using Vision-Language Driven Image Augmentation},
    booktitle = {Proceedings of the IEEE/CVF Winter Conference on Applications of Computer Vision (WACV)},
    month     = {January},
    year      = {2024},
    pages     = {4695--4704}
}

@misc{he2015deepresiduallearningimage,
      title={Deep Residual Learning for Image Recognition}, 
      author={Kaiming He and Xiangyu Zhang and Shaoqing Ren and Jian Sun},
      year={2015},
      eprint={1512.03385},
      archivePrefix={arXiv},
      primaryClass={cs.CV},
      url={https://arxiv.org/abs/1512.03385}, 
}

@misc{kingma2017adammethodstochasticoptimization,
      title={Adam: A Method for Stochastic Optimization}, 
      author={Diederik P. Kingma and Jimmy Ba},
      year={2017},
      eprint={1412.6980},
      archivePrefix={arXiv},
      primaryClass={cs.LG},
      url={https://arxiv.org/abs/1412.6980}, 
}

@misc{ye2025cleverhansmiragecomprehensive,
      title={The Clever Hans Mirage: A Comprehensive Survey on Spurious Correlations in Machine Learning}, 
      author={Wenqian Ye and Luyang Jiang and Eric Xie and Guangtao Zheng and Yunsheng Ma and Xu Cao and Dongliang Guo and Daiqing Qi and Zeyu He and Yijun Tian and Megan Coffee and Zhe Zeng and Sheng Li and Ting-hao and Huang and Ziran Wang and James M. Rehg and Henry Kautz and Aidong Zhang},
      year={2025},
      eprint={2402.12715},
      archivePrefix={arXiv},
      primaryClass={cs.LG},
      url={https://arxiv.org/abs/2402.12715}, 
}

@misc{nikzad2024csanetchannelwisespatiallyautocorrelated,
      title={CSA-Net: Channel-wise Spatially Autocorrelated Attention Networks}, 
      author={Nick Nikzad and Yongsheng Gao and Jun Zhou},
      year={2024},
      eprint={2405.05755},
      archivePrefix={arXiv},
      primaryClass={cs.CV},
      url={https://arxiv.org/abs/2405.05755}, 
}

@misc{park2018bambottleneckattentionmodule,
      title={BAM: Bottleneck Attention Module}, 
      author={Jongchan Park and Sanghyun Woo and Joon-Young Lee and In So Kweon},
      year={2018},
      eprint={1807.06514},
      archivePrefix={arXiv},
      primaryClass={cs.CV},
      url={https://arxiv.org/abs/1807.06514}, 
}

@misc{guo2024learningnoisylabelsconditional,
      title={Learning from Noisy Labels via Conditional Distributionally Robust Optimization}, 
      author={Hui Guo and Grace Y. Yi and Boyu Wang},
      year={2024},
      eprint={2411.17113},
      archivePrefix={arXiv},
      primaryClass={cs.LG},
      url={https://arxiv.org/abs/2411.17113}, 
}

@misc{zhang2017ageprogressionregressionconditionaladversarial,
      title={Age Progression/Regression by Conditional Adversarial Autoencoder}, 
      author={Zhifei Zhang and Yang Song and Hairong Qi},
      year={2017},
      eprint={1702.08423},
      archivePrefix={arXiv},
      primaryClass={cs.CV},
      url={https://arxiv.org/abs/1702.08423}, 
}

@techreport{wah2011cub200,
  author      = {Wah, Catherine and Branson, Steve and Welinder, Peter and Perona, Pietro and Belongie, Serge},
  title       = {The Caltech-UCSD Birds-200-2011 Dataset},
  institution = {California Institute of Technology},
  type        = {Technical Report},
  number      = {CNS-TR-2011-001},
  year        = {2011},
}

@misc{zhou2016placesimagedatabasedeep,
      title={Places: An Image Database for Deep Scene Understanding}, 
      author={Bolei Zhou and Aditya Khosla and Agata Lapedriza and Antonio Torralba and Aude Oliva},
      year={2016},
      eprint={1610.02055},
      archivePrefix={arXiv},
      primaryClass={cs.CV},
      url={https://arxiv.org/abs/1610.02055}, 
}

@misc{tiwari2023overcomingsimplicitybiasdeep,
      title={Overcoming Simplicity Bias in Deep Networks using a Feature Sieve}, 
      author={Rishabh Tiwari and Pradeep Shenoy},
      year={2023},
      eprint={2301.13293},
      archivePrefix={arXiv},
      primaryClass={cs.LG},
      url={https://arxiv.org/abs/2301.13293}, 
}

@misc{tsirigotis2023grouprobustclassificationgroup,
      title={Group Robust Classification Without Any Group Information}, 
      author={Christos Tsirigotis and Joao Monteiro and Pau Rodriguez and David Vazquez and Aaron Courville},
      year={2023},
      eprint={2310.18555},
      archivePrefix={arXiv},
      primaryClass={cs.LG},
      url={https://arxiv.org/abs/2310.18555}, 
}

@inproceedings{
he2025eva,
title={EvA: Erasing Spurious Correlations with Activations},
author={Qiyuan He and Kai Xu and Angela Yao},
booktitle={The Thirteenth International Conference on Learning Representations},
year={2025},
url={https://openreview.net/forum?id=zKvrOOBouT}
}

@INPROCEEDINGS{7780966,
  author={Yatskar, Mark and Zettlemoyer, Luke and Farhadi, Ali},
  booktitle={2016 IEEE Conference on Computer Vision and Pattern Recognition (CVPR)}, 
  title={Situation Recognition: Visual Semantic Role Labeling for Image Understanding}, 
  year={2016},
  volume={},
  number={},
  pages={5534-5542},
  doi={10.1109/CVPR.2016.597}}

@article{JMLR:v9:vandermaaten08a,
  author  = {Laurens van der Maaten and Geoffrey Hinton},
  title   = {Visualizing Data using t-SNE},
  journal = {Journal of Machine Learning Research},
  year    = {2008},
  volume  = {9},
  number  = {86},
  pages   = {2579--2605},
  url     = {http://jmlr.org/papers/v9/vandermaaten08a.html}
}

@article{Selvaraju_2019,
   title={Grad-CAM: Visual Explanations from Deep Networks via Gradient-Based Localization},
   volume={128},
   ISSN={1573-1405},
   url={http://dx.doi.org/10.1007/s11263-019-01228-7},
   DOI={10.1007/s11263-019-01228-7},
   number={2},
   journal={International Journal of Computer Vision},
   publisher={Springer Science and Business Media LLC},
   author={Selvaraju, Ramprasaath R. and Cogswell, Michael and Das, Abhishek and Vedantam, Ramakrishna and Parikh, Devi and Batra, Dhruv},
   year={2019},
   month=Oct, pages={336--359} }

@misc{loshchilov2017sgdrstochasticgradientdescent,
      title={SGDR: Stochastic Gradient Descent with Warm Restarts}, 
      author={Ilya Loshchilov and Frank Hutter},
      year={2017},
      eprint={1608.03983},
      archivePrefix={arXiv},
      primaryClass={cs.LG},
      url={https://arxiv.org/abs/1608.03983}, 
}

@misc{kim2023learningdebiasedclassifierbiased,
      title={Learning Debiased Classifier with Biased Committee}, 
      author={Nayeong Kim and Sehyun Hwang and Sungsoo Ahn and Jaesik Park and Suha Kwak},
      year={2023},
      eprint={2206.10843},
      archivePrefix={arXiv},
      primaryClass={cs.LG},
      url={https://arxiv.org/abs/2206.10843}, 
}

@article{Geirhos_2020,
   title={Shortcut learning in deep neural networks},
   volume={2},
   ISSN={2522-5839},
   url={http://dx.doi.org/10.1038/s42256-020-00257-z},
   DOI={10.1038/s42256-020-00257-z},
   number={11},
   journal={Nature Machine Intelligence},
   publisher={Springer Science and Business Media LLC},
   author={Geirhos, Robert and Jacobsen, J{\"o}rn-Henrik and Michaelis, Claudio and Zemel, Richard and Brendel, Wieland and Bethge, Matthias and Wichmann, Felix A.},
   year={2020},
   month=Nov, pages={665--673} }

@INPROCEEDINGS{5995347,
  author={Torralba, Antonio and Efros, Alexei A.},
  booktitle={CVPR 2011}, 
  title={Unbiased look at dataset bias}, 
  year={2011},
  volume={},
  number={},
  pages={1521-1528},
  doi={10.1109/CVPR.2011.5995347}}

@misc{xiao2020noisesignalroleimage,
      title={Noise or Signal: The Role of Image Backgrounds in Object Recognition}, 
      author={Kai Xiao and Logan Engstrom and Andrew Ilyas and Aleksander Madry},
      year={2020},
      eprint={2006.09994},
      archivePrefix={arXiv},
      primaryClass={cs.CV},
      url={https://arxiv.org/abs/2006.09994}, 
}

@article{article,
author = {DeGrave, Alex and Janizek, Joseph and Lee, Su-In},
year = {2021},
month = {07},
pages = {},
title = {AI for radiographic COVID-19 detection selects shortcuts over signal},
volume = {3},
journal = {Nature Machine Intelligence},
doi = {10.1038/s42256-021-00338-7}
}

@misc{beery2018recognitionterraincognita,
      title={Recognition in Terra Incognita}, 
      author={Sara Beery and Grant van Horn and Pietro Perona},
      year={2018},
      eprint={1807.04975},
      archivePrefix={arXiv},
      primaryClass={cs.CV},
      url={https://arxiv.org/abs/1807.04975}, 
}

@misc{ross2017rightrightreasonstraining,
      title={Right for the Right Reasons: Training Differentiable Models by Constraining their Explanations}, 
      author={Andrew Slavin Ross and Michael C. Hughes and Finale Doshi-Velez},
      year={2017},
      eprint={1703.03717},
      archivePrefix={arXiv},
      primaryClass={cs.LG},
      url={https://arxiv.org/abs/1703.03717}, 
}

@misc{selvaraju2019takinghintleveragingexplanations,
      title={Taking a HINT: Leveraging Explanations to Make Vision and Language Models More Grounded}, 
      author={Ramprasaath R. Selvaraju and Stefan Lee and Yilin Shen and Hongxia Jin and Shalini Ghosh and Larry Heck and Dhruv Batra and Devi Parikh},
      year={2019},
      eprint={1902.03751},
      archivePrefix={arXiv},
      primaryClass={cs.CV},
      url={https://arxiv.org/abs/1902.03751}, 
}

@misc{taghanaki2022masktunemitigatingspuriouscorrelations,
      title={MaskTune: Mitigating Spurious Correlations by Forcing to Explore}, 
      author={Saeid Asgari Taghanaki and Aliasghar Khani and Fereshte Khani and Ali Gholami and Linh Tran and Ali Mahdavi-Amiri and Ghassan Hamarneh},
      year={2022},
      eprint={2210.00055},
      archivePrefix={arXiv},
      primaryClass={cs.LG},
      url={https://arxiv.org/abs/2210.00055}, 
}

@misc{kirichenko2023layerretrainingsufficientrobustness,
      title={Last Layer Re-Training is Sufficient for Robustness to Spurious Correlations}, 
      author={Polina Kirichenko and Pavel Izmailov and Andrew Gordon Wilson},
      year={2023},
      eprint={2204.02937},
      archivePrefix={arXiv},
      primaryClass={cs.LG},
      url={https://arxiv.org/abs/2204.02937}, 
}

@misc{idrissi2022simpledatabalancingachieves,
      title={Simple data balancing achieves competitive worst-group-accuracy}, 
      author={Badr Youbi Idrissi and Martin Arjovsky and Mohammad Pezeshki and David Lopez-Paz},
      year={2022},
      eprint={2110.14503},
      archivePrefix={arXiv},
      primaryClass={cs.LG},
      url={https://arxiv.org/abs/2110.14503}, 
}

\clearpage
\section*{APPENDIX}
\label{sec:appendix}
\setcounter{section}{0}
\renewcommand{\thesection}{\arabic{section}}

\section{Algorithm}

Algorithm~\ref{alg:mask_attention} is the complete training procedure. A frozen
mask source---SAM or ImageNet Grad-CAM---is applied once to every training
image; the largest-area proposal is reduced to its largest connected component
and resized to $224{\times}224$. The mask source is then discarded, so it never
enters the MGA optimization loop. Each training step downsamples the mask to
the $7{\times}7$ feature grid, forms weights $W=1+(\gamma-1)m'$, replaces GAP
with the corresponding weighted average, and updates the ImageNet-initialized
ResNet-50 and linear head with Adam on cross-entropy. No group labels,
environment indices, or auxiliary losses are used. At inference, the mask pipeline is discarded entirely and no mask or spatial
weights are required; the trained model uses standard GAP ($W\equiv1$).

\begin{algorithm}[h]
\caption{Mask-Guided Attention (MGA) Training}
\label{alg:mask_attention}
\begin{algorithmic}[1]
\REQUIRE Dataset $\mathcal{D}=\{(x_i,y_i)\}_{i=1}^N$; mask source
         $\mathcal{M}\in\{\textsc{SAM},\textsc{GradCAM}\}$ with parameters
         $\theta_{\text{SAM}}$ or $(\theta_{\text{RN50}},\tau_{\text{GC}})$;
         backbone $\phi$; classifier $f$; hyperparameters $\gamma, T, \eta$
\ENSURE Trained classifier $f \circ \phi$
\STATE Initialize $\phi$ from ImageNet-pretrained ResNet-50
\FOR{each $x_i \in \mathcal{D}$}
    \IF{$\mathcal{M} = \textsc{SAM}$}
        \STATE $\{m_{i,j}\} \leftarrow$ \texttt{SamAutomaticMaskGenerator}$(x_i;\theta_{\text{SAM}})$
        \STATE $\tilde m_i \leftarrow \arg\max_j \mathrm{Area}(m_{i,j})$
    \ELSE
        \STATE $h_i \leftarrow \mathrm{Normalize}_{[0,1]}\!\big(\texttt{GradCAM}(x_i, y_i;\theta_{\text{RN50}})\big)$
        \STATE $\tilde m_i \leftarrow \mathbf{1}[h_i \geq \tau_{\text{GC}}]$
    \ENDIF
    \STATE $m_i \leftarrow \mathrm{LargestCC}(\tilde m_i)$; resize to $224{\times}224$
\ENDFOR
\STATE $\mathcal{D}' \leftarrow \{(x_i, y_i, m_i)\}_{i=1}^N$; discard auxiliary model $\theta_{\text{SAM}}$ or $\theta_{\text{RN50}}$
\FOR{epoch $= 1$ \TO $T$}
    \FOR{each minibatch $(x, y, m) \sim \mathcal{D}'$}
        \STATE $F \leftarrow \phi(x)$;\quad $W \leftarrow 1 + (\gamma-1)\cdot\mathrm{NearestNeighbor}(m, 7{\times}7)$
        \STATE $z \leftarrow f\!\left(\sum(F \odot W)/\sum W\right)$;\quad $\mathcal{L} \leftarrow \mathrm{CrossEntropy}(z, y)$
        \STATE Update $\phi, f$ via Adam($\eta$) on $\mathcal{L}$
    \ENDFOR
\ENDFOR
\STATE \textbf{Return} $f \circ \phi$
\end{algorithmic}
\end{algorithm}

\section{Gradient Scaling}
\label{sec:app-gamma}

The main text states that $W$ gates both the pooled representation and the
backward pass (Eq.~\ref{eq:grad-factor}) but does not make the relative
update rate explicit. For a binary mask the spatial gate equals $\gamma/Z$
on foreground locations and $1/Z$ on background locations, where
$Z=\sum_{u,v}W(u,v)$. Consequently
\begin{equation}
\frac{\partial\mathcal{L}/\partial F_{\mathrm{bg}}}
     {\partial\mathcal{L}/\partial F_{\mathrm{fg}}}
\;=\;
\frac{1}{\gamma}.
\label{eq:rel-grad}
\end{equation}
Increasing $\gamma$ therefore scales down background parameter updates by
exactly $1/\gamma$ relative to foreground updates, independently of the
loss. Combined with Eq.~\ref{eq:alpha-fg}, the share of pooled mass on
background pixels is $(1-\pi)/(\gamma\pi+1-\pi)$, which is strictly
decreasing in $\gamma$ for any $\pi\in(0,1)$. These two identities are the
mechanism behind the empirical $\gamma$ sweep: moderate $\gamma$ (we use
$1.5$) tilts both evidence and gradients toward the object, while large
$\gamma$ approaches a hard foreground pool and can discard useful context,
matching the BAR drop of $2.7$ points from $\gamma=1.5$ to $4$.

\section{Compute}

Table~\ref{tab:compute} reports cost for a 50-epoch run at $224{\times}224$.
Weighted pooling introduces no parameters, so MGA and the vanilla baseline
both have $23.51$M weights and identical inference FLOPs. Training FLOPs
rise from $314.01$ to $619.74$~GBil.\ per epoch ($1.97\times$) because the
mask must be broadcast and applied at every spatial location; this overhead
is confined to training. SAM ViT-H mask generation costs $2530$~GBil.\ once
and is cached across seeds and $\gamma$ sweeps. Grad-CAM is much cheaper
($12.42$~GBil.) because it is a single forward--backward pass through a
frozen ResNet-50. Practitioners who already store SAM masks therefore pay
only the training-FLOP multiplier; those who use Grad-CAM pay a negligible
precomputation cost as well.

\section{Implementation Details}

All classifiers are ImageNet-pretrained ResNet-50 models with a linear head,
fine-tuned with Adam and cosine annealing on standard cross-entropy. Images
are resized and center-cropped to $224{\times}224$. We report
mean$\,\pm\,$std over three seeds. The default foreground weight is
$\gamma=1.5$; we also evaluate $\{2,3,4\}$. Single-layer MGA applies WAP at
\texttt{layer4} ($2048\times 7\times 7$); double-layer MGA applies it at
\texttt{layer3} ($1024\times 14\times 14$) and \texttt{layer4} and
concatenates the two pooled vectors into a $3072$-d descriptor. SAM masks
use the ViT-H \texttt{SamAutomaticMaskGenerator}, binarized at $128/255$.
Grad-CAM masks use a frozen ImageNet ResNet-50, min--max normalized and
thresholded at $\tau_{\mathrm{GC}}=0.5$. Both retain the largest connected
component. Geometric augmentations (rotation, horizontal flip, random
resized crop) are applied jointly to image--mask pairs; photometric jitter
is applied to images only. Group labels, when they exist, are used only to
stratify evaluation splits.

\section{Benchmark Protocol}

We use three standard spurious-correlation benchmarks, each isolating a
different shortcut. BAR~\citep{nam2020learningfailuretrainingdebiased} is built from imSitu
action photographs whose labels co-occur with a characteristic scene
(\eg, climbing/rock face, diving/underwater, fishing/riverbank). Accuracy
is reported per action and on average. UTKFace~\citep{zhang2017ageprogressionregressionconditionaladversarial} is gender classification with
ethnicity as the unobserved bias attribute
($18{,}964$/$2{,}370$/$2{,}371$ train/val/test). Waterbirds
\citep{sagawa2020distributionallyrobustneuralnetworks} pastes CUB-200 birds onto Places
backgrounds with a $95/5$ majority/minority split. The four evaluation
groups are landbird--land (LL), landbird--water (LW), waterbird--land (WL),
and waterbird--water (WW). ``Conflicting'' denotes the two minority pairings
(LW, WL); WL is typically the worst group, because waterbirds on land
violate the dominant water-background cue. Group membership is never an
optimization input.

\section{Mask Failure Cases}

Two failure modes matter in practice. First, SAM's largest-area rule can
select the wrong region when the target object is smaller than a salient
background surface. In such cases, the largest-area heuristic may assign
the foreground prior to contextual regions rather than the object itself.
Class-aware Grad-CAM can partially mitigate this failure mode by deriving
the spatial prior from class-discriminative responses. Second, Grad-CAM inherits the localization of
a frozen ImageNet classifier, so masks degrade when the target domain
leaves ImageNet's support---the same reason Grad-CAM underperforms SAM on
Waterbirds average accuracy ($92.23\%$ vs.\ $97.64\%$) even as its softer,
class-conditioned gate improves the conflicting group ($85.37\%$ vs.\
$82.74\%$). Neither source is assumed correct at the pixel level:
Eq.~\ref{eq:alpha-fg} requires only that the mask place slightly more mass
on true foreground than on background. Pixel-perfect segmentation is
therefore unnecessary, but a systematically inverted mask would reverse the
inductive bias. We do not currently detect or reject such masks
automatically.

\end{document}